\documentclass[letterpaper, 10 pt, conference]{ieeeconf}

\IEEEoverridecommandlockouts
\usepackage[english]{babel}
\usepackage{amsmath}
\usepackage{amssymb}
\usepackage{booktabs}
\usepackage{caption}
\usepackage[dvips]{graphicx}
\usepackage{multirow}
\usepackage{amsfonts}
\usepackage{breakurl}
\usepackage{enumerate}
\usepackage{tabularx}
\usepackage{algpseudocode}
\usepackage{bm}
\usepackage{enumerate}
\usepackage{adjustbox}
\usepackage{xcolor}
\usepackage{siunitx}
\usepackage{booktabs}
\usepackage{mdframed}
\usepackage{adjustbox}
\usepackage{authblk}
\usepackage{color}
\usepackage{xurl}
\usepackage{subcaption}
\usepackage{cite}
\makeatletter
\let\NAT@parse\undefined
\makeatother
\usepackage{float}
\usepackage{pifont}
\usepackage{hyperref}
\usepackage{amssymb}
\usepackage{mathtools}
\usepackage{adjustbox}
\usepackage{subcaption}
\usepackage{xcolor} 

\usepackage{lipsum} 

\usepackage{algorithm}
\usepackage{algpseudocode}

\newcommand{\mrunal}[1]{{\color{black}#1}}
\newcommand{\miguel}[1]{{\color{black}#1}}

\newcommand{\DetectVLM}{\operatorname{Detect}_{\mathrm{VLM}}}

\usepackage[toc,sort=use]{glossaries}
\usepackage{array}
\newglossary[slg]{symbols}{sym}{sbl}{List of Symbols}
\newglossary[slg]{hidden}{sym}{sbl}{Hidden Symbols}
\DeclareMathAlphabet{\mathpzc}{OT1}{pzc}{m}{it}
 
\newcommand{\glo}[3]{
	\newglossaryentry{#1}
	{
	  name=#2,
	  description=#3,
	}
}
\newcommand{\glom}[4]{
	\newglossaryentry{#1}
	{
	  name={\ensuremath{#2}},
	  symbol={\ensuremath{#3}},
	  description=#4,
	  type=symbols,
	}
}
\newcommand{\glomh}[4]{
	\newglossaryentry{#1}
	{
	  name={\ensuremath{#2}},
	  symbol={\ensuremath{#3}},
	  description=#4,
	}
}

\glo{naiive}{naive}{ratio of circumference of circle to its
               diameter}

\glomh{linx}{A}{A}{Input matrix.}
\glomh{linp}{C}{C}{parameter matrix.}

\glom{sgn}{\chi}{\chi}{Indicator function}
\glom{error}{e}{e}{Desired roll}
\glom{roll}{\phi}{\phi}{roll}
\glom{pitch}{\theta}{\theta}{pitch}
\glom{yaw}{\psi}{\psi}{yaw}
\glom{droll}{ p}{ p}{roll}
\glom{dpitch}{ q}{ q}{pitch}
\glom{dyaw}{ r}{ r}{yaw}
\glom{angles}{\mathbf{\Theta}}{\mathbf{\Theta}}{Robot attitude}
\glom{dangles}{\mathbf{\Omega}}{\mathbf{\Omega}}{Angular velocities}
\glom{id}{k}{k}{general id of robot used in description of control method and estimation}

\glom{thrust}{F}{F}{Thrust}
\glom{u}{\mathbf{u}}{\mathbf{u}}{control input}
\glom{w}{\mathbf{w}}{\mathbf{w}}{control input}
\glom{angular}{\omega}{\omega}{angular speed}

\glom{worldf}{\mathcal{I}}{\mathcal{I}}{World frame}
\glom{loadf}{\mathcal{L}}{\mathcal{L}}{Load frame}
\glom{robotf}{\mathcal{B}}{\mathcal{B}}{Body frame}
\glom{camf}{\mathcal{C}}{\mathcal{C}}{Camera frame}

\glom{tag}{\mathpzc{t}_p}{\mathpzc{t}_p}{Tag}
\glom{robots}{\mathcal{R}}{\mathcal{R}}{Set of a team of robots}
\glom{robotl}{\mathbf{x}}{\mathbf{x}}{Robot location.}
\glom{robot}{\mathbf{x}}{\mathbf{x}}{Robot location.}
\glom{width}{\mathpzc{w}}{\mathpzc{w}}{Robot width.}
\glom{height}{\mathpzc{h}}{\mathpzc{h}}{Robot height.}
\glom{orientations}{\Psi}{\Psi}{Robot orientations.}
\glom{orientation}{\psi}{\psi}{Robot orientation.}
\glom{structure}{\mathit{S}}{\mathit{S}}{Structure}
\glom{structureset}{\mathcal{S_F}}{\mathcal{S_F}}{Structure set}
\glom{component}{\mathit{S}}{\mathit{S}}{Structure}

\glom{targets}{\mathcal{Z}}{\mathcal{Z}}{Target points}
\glom{targetse}{\mathcal{Z}^E}{\mathcal{Z}^E}{Expanded target points}
\glom{target}{z}{z}{Robot location.}

\glom{tree}{\mathcal{T}}{\mathcal{T}}{Assembly tree.}
\glom{tedges}{\mathcal{E}^\mathcal{T}}{\mathcal{E}^\mathcal{T}}{Edges of the Assembly tree.}
\glom{tvertices}{\mathcal{V}^\mathcal{T}}{\mathcal{V}^\mathcal{T}}{Vertices of the Assembly tree.}
\glom{tivertices}{\mathcal{V}^{\mathcal{T}_i}}{\mathcal{V}^{\mathcal{T}_i}}{Vertices of the Assembly tree.}

\glom{graph}{\mathcal{G}}{\mathcal{G}}{Communication graph}
\glom{cgraph}{\hat{\mathcal{G}}}{\hat{\mathcal{G}}}{Canonical robust graph}
\glom{vertices}{\mathcal{V}}{\mathcal{V}}{Set of Vertices}
\glom{neighbors}{\mathcal{N}_i}{\mathcal{N}}{Neighbors for node $i$}
\glom{edges}{\mathcal{E}}{\mathcal{E}}{Set of Edges}
\glom{neighborsi}{\mathcal{J}_i}{\mathcal{J}}{Inclusive Neighbors for node $i$}
\glom{removed}{\mathcal{R}}{\mathcal{R}}{Removed nodes}
\glom{normal}{\mathcal{N}}{\mathcal{N}}{Normal nodes}
\glom{strongset}{\mathcal{F}}{\mathcal{F}}{Strong nodes}
\glom{weakset}{\mathcal{W}}{\mathcal{W}}{Weak nodes}
\glom{candidates}{\mathcal{C}}{\mathcal{C}}{Candidate points}
\glom{boundary}{\mathcal{P}}{\mathcal{P}}{Objective points}

\glom{loc}{v}{v}{Node location in the space}
\glom{val}{x}{x}{Variable of interest of the node}

\glom{received}{\mathcal{P}_i^t}{\mathcal{P}}{Set of received values by node $i$ a the time interval 
}

\usepackage{longtable}              
\makeatletter
\let\saved@longtable\longtable
\long\def\foo#1\LT@err#2#3#4!!{\def\longtable{#1#4}}
\expandafter\foo\longtable!!

\long\def\foo#1\@outputpage#2\@outputpage#3!!{%
	\def\LT@output{#1\@opcol#2\@opcol#3}}
\expandafter\foo\LT@output!!
\makeatother

\newglossarystyle{symboltable}{%
	{
		\begin{table} 
			\caption{List of Symbols}	
			\label{table:list_symbols}	
			\begin{center}	
				\begin{tabular}{|l|m{6.5cm}|}		
				}{
				\hline
			\end{tabular}
		\end{center}
	\end{table}	
}%
\renewcommand{\glossarysection}[2][]{} 
\renewcommand
*
{\glossaryheader}{
	\hline
	\textbf{Symbol}
	&
	\textbf{Description}
	\\\hline
}%
\renewcommand
*

{\glsgroupheading}[1]{}%
\renewcommand
*
{\glsgroupskip}{}%
\renewcommand
*
{\glossentry}[2]{%
	\glstarget{##1}{\glossentryname{##1}}
	&
	\space \glossentrydesc{##1}
	.
	\\
}%
\renewcommand
*
{\subglossentry}[3]{%
	\glossentry{##2}{##3}}%
}

 \usepackage{cite}

\usepackage{wasysym}  
\author{}
\author{Miguel Gil-Castilla$^{1,2,*}$,
Mrunal Sarvaiya$^{1,*}$,
Guillermo Heredia$^{2}$,
Anibal Ollero$^{2}$,
and Giuseppe Loianno$^{1}$%
\thanks{$^{*}$Equal contribution.}%
\thanks{$^{1}$The authors are with the University of California, Berkeley,
Department of Electrical Engineering and Computer Sciences,
Berkeley, CA 94720, USA.
{\tt\footnotesize email: \{mrunaljsarvaiya, loiannog\}@eecs.berkeley.edu}.}%
\thanks{$^{2}$The authors are with the University of Seville,
GRVC Robotics Laboratory, Seville, 41092, Spain.
{\tt\footnotesize email: \{mgil8, guiller, aollero\}@us.es}.}%
}

\title{\LARGE \bf Prompt2Fly: An LLM and Vision-Language Behavior Tree Framework for Autonomous Aerial Transportation}

\begin{document}

%

\makeatletter
\g@addto@macro\@maketitle{
\setcounter{figure}{0}
   \centering
    \includegraphics[width=\textwidth, trim=55 60 65 40, clip]{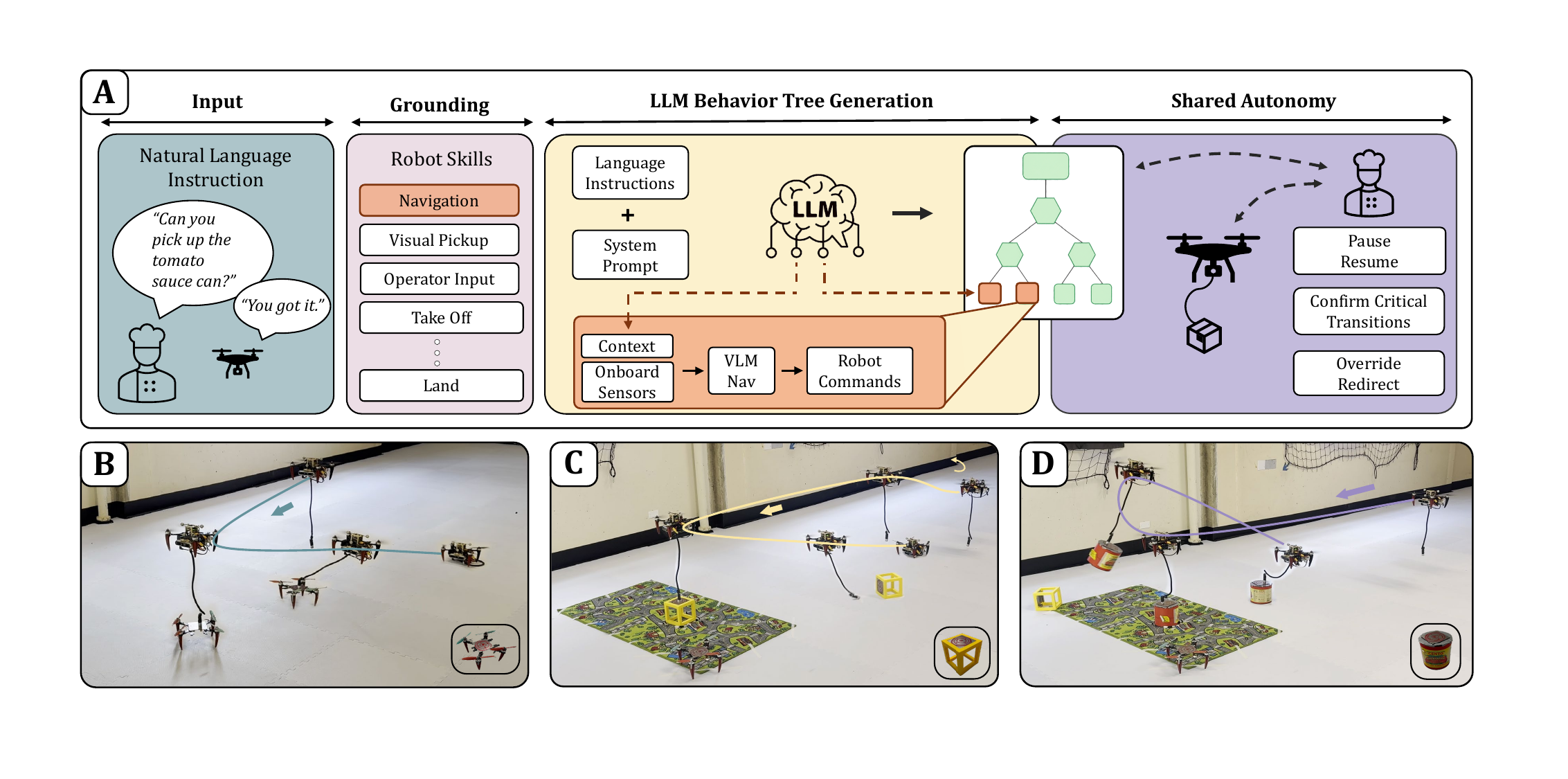} 
    \vspace{-10pt}
    \captionof{figure}{
\textbf{(A) Overview of Prompt2Fly.}
The user provides a natural-language (NL) instruction to the aerial robot. An LLM, grounded in a predefined set of robot capabilities such as visual navigation and position control, parses the instruction and generates an executable Behavior Tree (BT). The BT is then deployed on the robot with a human in the loop, allowing the operator to supervise safety-critical transitions, including payload-pickup/dropoff confirmation and emergency-stop execution.
\protect\\[1pt]
\textbf{(B--D) Real-world zero-shot payload transportation with Prompt2Fly:}
We demonstrate generalization across objects with substantially different geometry, appearance, and dynamics by transporting \textbf{(B)} another quadrotor, \textbf{(C)} a yellow cube, and \textbf{(D)} a tomato sauce can.
}
    \label{fig:cover_page}
    \vspace{-10pt}
}
\makeatother

\maketitle
\begin{abstract}
Aerial robots are versatile platforms for efficient package transportation in safety-critical scenarios, but reliable long-horizon mission execution requires effective collaboration with human supervisors. Enabling shared autonomy for these aerial systems requires natural-language communication, interpretable task decomposition, and explicit mechanisms for human oversight of safety-critical decisions. To address these challenges, we present Prompt2Fly, a hierarchical framework that combines large language models (LLMs) and vision-language models (VLMs) to translate natural-language commands into executable aerial payload-transportation missions using egocentric robot observations. Prompt2Fly employs an LLM to generate reactive behavior trees grounded in validated aerial transportation behaviors, while extracting task-relevant context to condition VLM-based navigation skills. This architecture combines the semantic reasoning and generalization capabilities of pretrained models with the interpretability and modularity of established planning and control algorithms. We demonstrate Prompt2Fly on cable-suspended payload transportation, where the system's underactuated and coupled payload dynamics introduce multiple challenges. We validate the framework through extensive real-world experiments using onboard cameras and a magnetic pickup mechanism. The system identifies and  transports payloads in various environments and under different task specifications. To the best of our knowledge, Prompt2Fly is the first system to demonstrate vision-language-based autonomous payload transportation using slung-load aerial robots.
\end{abstract}

\section*{Supplementary material}
{\noindent\textbf{Website:} \url{mrunaljsarvaiya.github.io/prompt2fly}}
\IEEEpeerreviewmaketitle


\section{Introduction}
Aerial vehicles, particularly quadrotors with cable-suspended payloads, provide a versatile platform for transporting objects in applications such as search and rescue~\cite{LoiannoRAL2018}, inspection~\cite{trujillo2019}, and package delivery~\cite{lihumanaware2025}. Their ability to traverse cluttered environments and access locations that are difficult or unsafe for ground vehicles makes them especially valuable in time-critical and physically constrained settings~\cite{sarvaiyapolyfly2025}.

To enhance accessibility of aerial transportation systems to non-expert users, these systems should enable people to specify tasks in the way humans naturally communicate: through language. Therefore, in this work, our goal is to develop an approach that translates high-level language commands describing a payload transportation mission into safe, and executable actions for a quadrotor with a suspended payload. While prior works demonstrated effective planning and control for end-to-end payload transportation~\cite{belkhale2021model, li2026adplanner, luo2023timeoptimal}, these approaches assume predefined state or payload representations, do not incorporate language or vision into the task specification, and do not address transporting random objects using egocentric observations. Furthermore, recent advances in vision-language-action (VLA) models~\cite{tucker2026pimakeflyphysicsguided, mehboob2026dronevla} have demonstrated the potential to learn end-to-end mappings from observations and language instructions directly to control actions. Although these approaches are powerful, they can be brittle during real-world deployment due to distribution shift, limited training coverage, and the sim-to-real gap. End-to-end policies also suffer from limited interpretability, making it difficult to understand their decisions, diagnose failures, or verify that their actions will be safe. Moreover, these methods often do not fully leverage existing task-specific behaviors that have already been developed and validated on real robotic systems. These limitations are particularly critical in dynamically unstable aerial transportation systems, where unsafe actions can lead to catastrophic consequences. Behavior Trees (BTs)~\cite{Colledanchise_2018,SurveyBTandAI, gilcastilla2026modular}, on the other hand, compose previously tested robot behaviors into interpretable task structures with explicit failure handling and natural points for human intervention, making them a strong foundation for tackling these challenges. 


To address these gaps, we present Prompt2Fly, a hierarchical framework that combines the semantic reasoning capabilities of modern learning-based models, the interpretability of BTs and the reliability of established planning and control methods. As shown in Fig.~\ref{fig:cover_page}, given a natural-language (NL) instruction, a large language model (LLM) generates a BT grounded in validated aerial transportation behaviors, decomposing the task into a sequence of executable, robot-specific skills. The LLM extracts task-relevant language context for each vision-language model (VLM)-based behavior, conditioned on its role within the BT. This context guides VLM-based navigation using egocentric visual observations, enabling the transportation of unseen payloads without predefined object models.

With Prompt2Fly, a user can instruct the robot to \textit{“Pick up the red box next to the ladder, and bring it to the drop-off point”}\footnote{This command is shown for illustrative purposes. The complete prompt is provided in Fig.~\ref{fig:ladder_exp}.}. In response, the LLM generates a BT that first locates the ladder to obtain a better view of the red box, then navigates to and picks up the payload, transports it to the drop-off point, and finally releases it. Each behavior is executed using the corresponding verified perception, planning, and control modules. This structure preserves the flexibility of language-based task specification while improving interpretability and robustness during real-world deployment.

Therefore, the main contributions of this work can be summarized as follows:
\begin{itemize}
    \item \textbf{Language-Guided Behavior Tree Generation for Robot Autonomy:} A language-to-behavior-tree framework that uses pretrained LLMs without task-specific fine-tuning to compose aerial transportation behaviors into executable BTs and generate behavior-specific VLM context, supporting real-world  deployment.
    \item \textbf{VLM-Based Suspended-Payload Transportation Planner:} A vision-language-conditioned planner tailored to aerial transportation systems that leverages VLMs to generate robot commands for the autonomous transportation of random objects from onboard camera observations.
    \item \textbf{Shared Autonomy Through Human-In-The-Loop Supervision:} A collaborative human-in-the-loop architecture built on reactive BTs, allowing an operator to respond to safety-critical behavior transitions. 
    \item \textbf{Real-World Validation:} Extensive real-world experiments, demonstrating end-to-end execution of diverse payload-transportation missions using multiple onboard cameras and a magnetic pickup mechanism. To the best of our knowledge, Prompt2Fly is the first system to demonstrate vision-language-based autonomous transportation tasks with cable-suspended payloads.
\end{itemize}

    


\section{Related Works}

\textbf{Behavior Trees as a Mission Representation.}\label{ssec:rw_bt}
BTs originated as a widely used tool in computer game development~\cite{millington2009artificial}. Their adoption in robotics was formalized in~\cite{Colledanchise_2018}, which connected BT execution to controlled hybrid dynamical systems and established BTs as a modular, reactive framework that generalized earlier architectures such as finite-state machines (FSMs).
Within the robotics ecosystem, this theoretical
foundation translated into practical adoption. For example, Nav2~\cite{Macenski_2020}
employs a BT to coordinate navigation tasks in dynamic environments, one of the
clearest examples of BTs replacing a hand-coded state machine at the core of
a widely deployed robotic system. This adoption was driven by properties that FSMs
lack by construction~\cite{SurveyBTandAI}.
Specifically, BTs allow new skills to be added as nodes without modifying existing transitions. Unlike end-to-end learned policies, they also provide an inspectable execution path and deterministic behavior for fixed inputs, enabling control to be returned to the operator at well-defined points during execution. Building on these properties, in this work, we introduce aerial-transportation-specific composition primitives.

These properties have also motivated the use of BTs for aerial autonomy. For example,~\cite{Rocamora2024} uses BTs to support adaptive mission execution, including handling battery constraints and resuming interrupted inspection missions. While this work demonstrates the benefits of BTs in aerial systems, its mission tree is manually designed and cannot be created through NL commands. We move beyond this paradigm by generating aerial-transportation-specific BTs directly from language, incorporating vision-based behaviors grounded in egocentric observations, and exposing explicit operator intervention points for shared-autonomy execution.

\textbf{Language-Guided Behavior Tree Generation for Robot Autonomy.}\label{ssec:rw_groundedLLM-2-BT}
{
Recent works have explored generating executable task logic from NL instructions. Code as Policies~\cite{cap2022} synthesizes Python programs through few-shot prompting, while Voyager~\cite{wang2023voyageropenendedembodiedagent} builds and reuses executable code skills in Minecraft. However, both rely on programmatic execution rather than the explicit structure and reactivity of BTs. LLM-BT~\cite{llmbt2023} instead generates BTs, but maps LLM-produced task descriptions to predefined action templates rather than grounding generation directly in the robot's available skills. Prompt2Fly directly composes validated aerial robotic behaviors into BTs, enabling structured execution, verification, and operator intervention.
}

Similar to our work, where onboard vision conditions models, the approach proposed in~\cite{wake2025vlmdrivenbehaviortreecontextaware} employs a VLM to evaluate free-form visual conditions against egocentric images at runtime, enabling visually conditioned behaviors. However, its BTs use hardware-agnostic action nodes that are mapped separately to robot-specific routines. In contrast, Prompt2Fly grounds generation directly in the aerial transportation platform's executable skills.


BTGenBot~\cite{btgenbot2024} was the first to demonstrate on-robot BT generation using a fine-tuned LLM, while BTGenBot-2~\cite{btgenbot2_2026} adds pre- and runtime error recovery. However, both rely on task-specific fine-tuning. Prompt2Fly instead uses pretrained LLMs without fine-tuning and grounds generation at inference time in the robot's available skills, enabling subtrees to be composed into long-horizon missions.



Beyond BT generation, prior works also differ in how autonomy is shared between the robot and operator. Some methods blend operator commands directly into trajectory generation~\cite{Luca2025, Luca2026}, while SRDrone~\cite{SRDrone} allows the LLM to diagnose failures and autonomously refine the mission. Prompt2Fly instead restricts the LLM to high-level reasoning, composing pre-validated BT subtrees while lower-level planners and controllers execute the requested behaviors. The BT also exposes explicit operator intervention points for safety-critical decisions such as pickup confirmation and emergency stop. Its reactive structure further allows the operator to preempt and redirect the mission at any time during execution. 

\textbf{Aerial Payload Transportation.} 
Prior works have made significant progress in state-based planning and control for the complete transportation process~\cite{belkhale2021model, li2026adplanner, luo2023timeoptimal}. However, these methods rely on predefined state or object representations, limiting their applicability in unstructured environments where arbitrary objects must be identified directly from egocentric sensors. Other works~\cite{lopez2022cnn, guo2020image} have also explored vision-based autonomous pickup. However, they rely on predefined visual representations and do not support arbitrary, operator-specified payloads at runtime. In parallel, in~\cite{tucker2026pimakeflyphysicsguided, mehboob2026dronevla} the authors advance aerial transportation using alternative platforms, such as aerial manipulators. Specifically, \cite{tucker2026pimakeflyphysicsguided} adapts $\pi_0$~\cite{black2024pi0} to a range of aerial manipulation tasks, but the proposed solution relies on exocentric cameras and off-board inference. Similarly, \cite{mehboob2026dronevla} executes its model on a ground station due to onboard compute limitations. Rather than relying on large pretrained policies such as $\pi_0$ with high inference and compute demands, we develop an interpretable method that composes validated robot behaviors and executes them onboard leveraging egocentric observations. Similar to~\cite{mehboob2026dronevla}, we employ pretrained vision models~\cite{CLIPSeg, groundingDino} for language-conditioned object detection. We then use these detections to drive an onboard visual-servoing framework that enables closed-loop navigation and payload transportation of arbitrary objects.
\section{Methodology}
\label{sec:methodology}
\subsection{Task Setup} 

\begin{figure}[!t]
    \centering
    \includegraphics[width=\columnwidth, trim=130 100 630 80, clip]{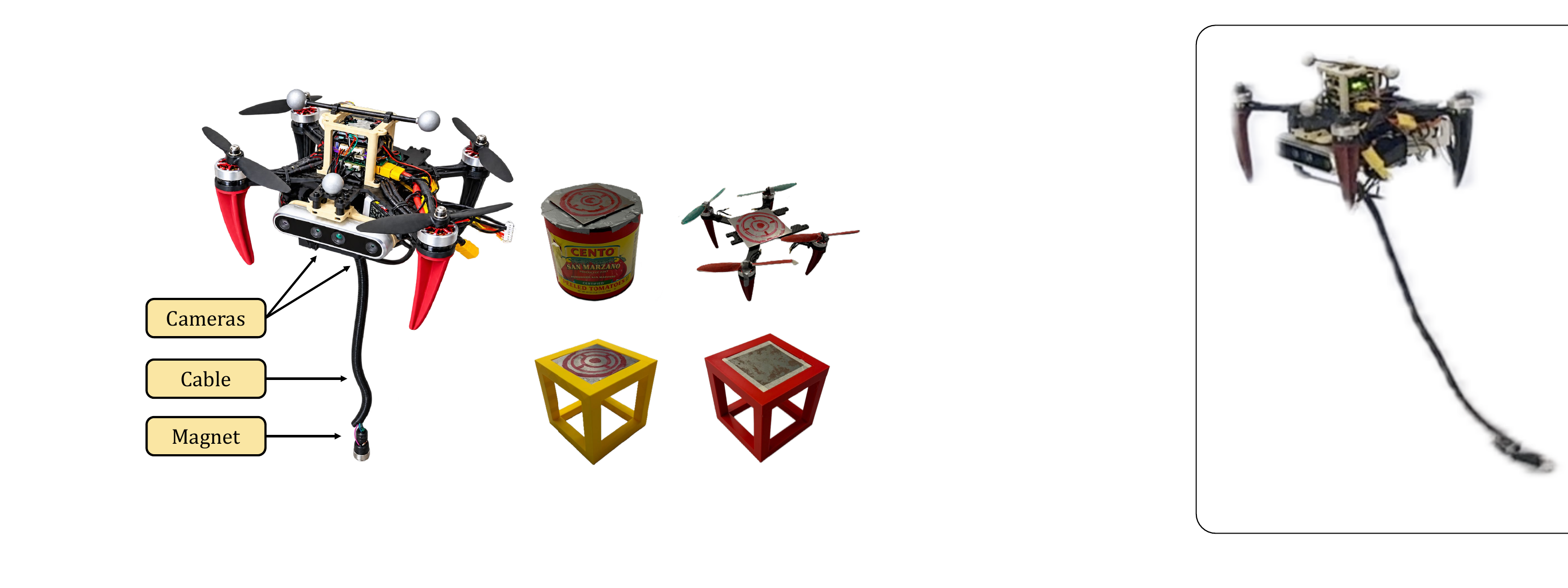}
    \caption{\textbf{Left:} Quadrotor with a suspended payload and the magnetic pickup mechanism. \textbf{Right:} The four different payloads transported with our method. Each uses a flat metal plate for magnetic attachment, with varying appearances and optional bullseye markings to aid pickup localization.}
    \label{fig:robot_rep}
    \vspace{-10pt}
\end{figure}

Our goal is to enable autonomous payload transportation where task specifications are provided by a user through NL. We consider a system consisting of a quadrotor equipped with a cable-suspended magnetic attachment mechanism as shown in Fig.~\ref{fig:robot_rep}. To pick up a payload, the robot must align the magnet at the end of the cable with a metal plate mounted on the object’s upper surface. Each payload is equipped with a metal plate to enable magnetic attachment. 
We also consider a shared-autonomy setting, where the operator can intervene and confirm safety-critical decisions during mission execution. As shown in Fig.~\ref{fig:cover_page}, Prompt2Fly addresses this problem by translating the language instruction into a BT, and executing the resulting tree using onboard visual observations. 

\subsection{Behavior Trees}\label{subsec:behavior_trees}
A BT is a hierarchical model that structures decision-making by decomposing a complex mission into reusable behaviors or subtrees. Execution is driven by a tick, issued at the root at a fixed rate and propagated through the tree until it reaches a leaf. Each visited node returns \texttt{SUCCESS}, \texttt{FAILURE}, or \texttt{RUNNING}, which determines whether its parent advances, retries, or selects an alternative branch. \textit{Control-flow} nodes, such as \textit{Sequence}, \textit{Fallback}, and \textit{Parallel}, route ticks among their children and interpret these returned statuses, while \textit{execution} nodes at the leaves perform the actual work. \textit{Actions} execute tasks, whereas \textit{Conditions} evaluate the mission or environment without modifying it. A \textit{subtree} groups a control-flow node and its descendants into a reusable unit that can be referenced by a single name. Our mission generator reasons over these subtrees rather than individual leaf actions. We refer the reader to~\cite{Colledanchise_2018} for a complete treatment of BT semantics.

Unlike an FSM, where adding pause, resume, or preemption can require modifying transitions across multiple states~\cite{FSMvsBT2023}, a BT localizes these behaviors to a small number of control-flow nodes without altering the rest of the tree. This modularity makes BTs well suited for reactive human-in-the-loop execution. A standard \textit{Sequence}, however, is memoryless: if halted and reticked from the root, its children restart from the beginning, discarding prior progress. We address this with a custom \texttt{ResumableSequence}, which behaves as a standard Sequence during execution but resumes from the last reached child after an interruption. To enable preemption, we place the mission inside a \textit{Reactive} composition that re-evaluates its children in priority order at every tick. A priority branch ahead of the mission is, therefore, checked continuously and can immediately interrupt the active behavior without waiting for the current step to finish.

\subsection{Natural Language to Behavior Trees} 
\label{subsec:nl_to_bt}
 
We seek to convert language instructions into a verified and executable BT. To achieve this reliably and avoid hallucinations, we include relevant context and propose a closed loop autonomous verification process. First, each request includes a system prompt that grounds BT generation by specifying the available nodes, required parameters, a syntax example illustrating the required BT format, and a catalogue of reusable, pre-authored mission subtrees with short NL descriptions. This is combined with the operator request and sent to the LLM. LLM inference is performed through a cloud-hosted API, and only the generated BT is deployed to the robot for execution. Rather than composing a mission from primitive behaviors, the model invokes high-level, pre-validated aerial transportation behaviors, which both shortens the generated tree and reduces the likelihood of hallucinations. 

The generated tree is then forwarded to the flight executor after passing a pre-flight, deterministic validator that checks whether the tree is valid. This validator checks if a set of pre-specified instructions are met. The instructions are part of the system prompt that is provided before deployment. For example, the operator must have the highest priority to interrupt the mission, while a behavior failure must trigger a contingency maneuver such as hovering or landing. These rules can be checked independently of the LLM output.


Finally, the BT goes through a self-correction loop so that the LLM can learn from its mistakes. The itemized list of violated rules is appended to the conversation as feedback, and the model is asked to produce a corrected tree on the next turn, up to a fixed retry budget of three attempts. This lightweight refinement process allows most requests to converge within one or two iterations. 


\subsection{Semantic Perception} 
\label{subsec:semantic_perception}

\begin{figure}[!t]
    \centering
    \includegraphics[width=\columnwidth, trim=30 150 60 0, clip]{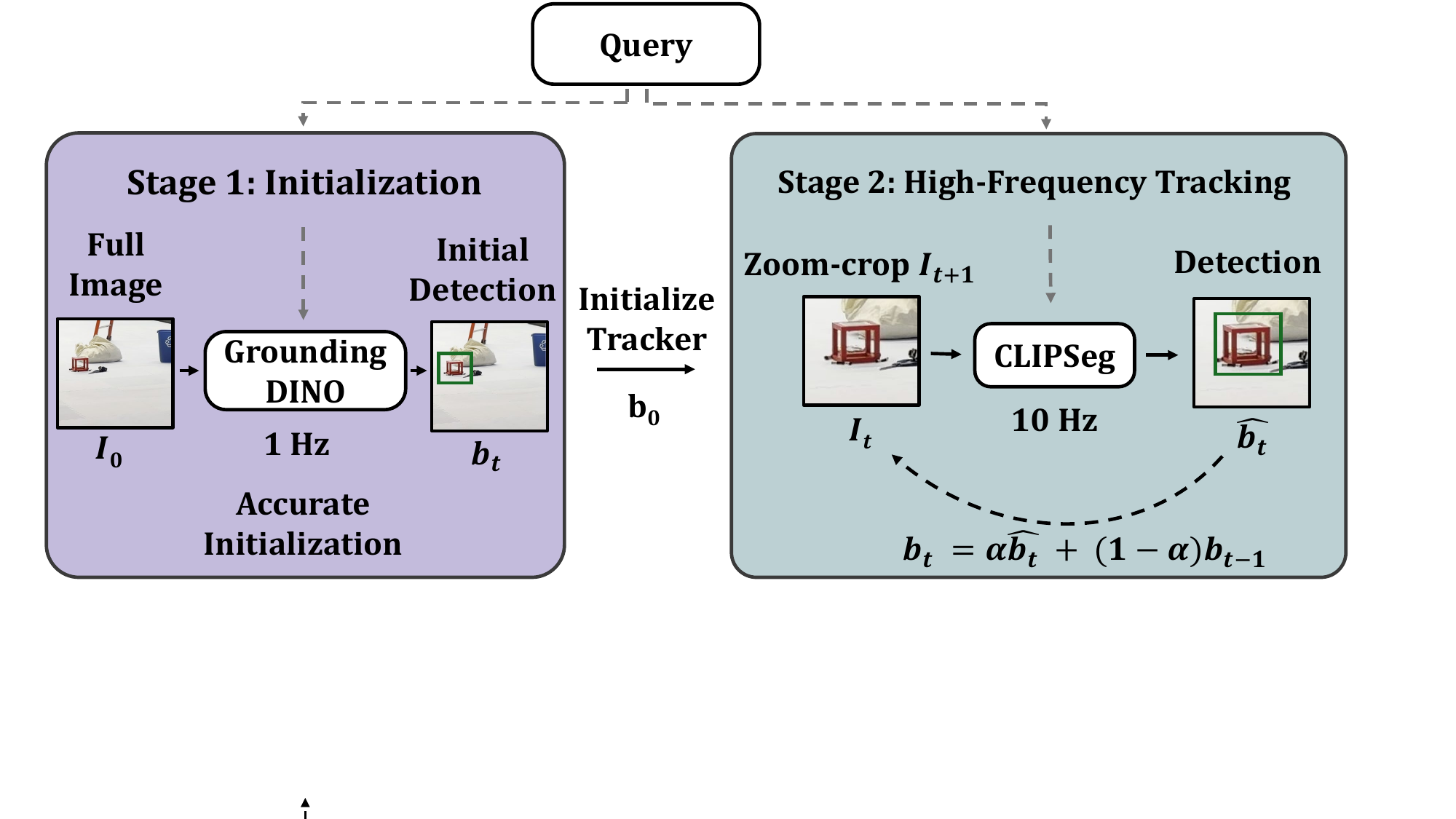}
    \caption{\textbf{Overview of the onboard two-stage semantic perception pipeline.} Grounding DINO provides an accurate full-image initialization from the language query, after which CLIPSeg performs high-frequency tracking. The updated detection is recursively used to define the crop for the next frame, reducing the visual search space while maintaining robust target detection.}
    \label{fig:vlm_loop}
    \vspace{-5pt}
\end{figure}

Prompt2Fly generates BTs whose skills enable the robot to navigate toward a payload based on its semantic appearance rather than a pre-programmed pose. To ground this, the LLM provides each VLM behavior with a NL description of the target conditioned on its role in the BT, for example, ``tomato sauce can'', as shown in Fig.~\ref{fig:cover_page}. These contexts, $c_f$ and $c_d$, are fed into the perception stage responsible for locating the target through egocentric information.

\begin{table}[!t]
\caption{Notation}
\centering
\begin{tabularx}{0.48\textwidth}
{>{\hsize=0.82\hsize}X >{\hsize=1.17\hsize}X}
\hline
$I_{f,t}$, $I_{d,t}$ & frontal and downward images at time $t$ \\

$D_{f,t}$ & frontal depth image at time $t$ \\

$c_f$, $c_d$ & frontal and downward VLM context \\

$\mathbf{b}_t=(c_{x,t},c_{y,t},w_t,h_t)$ & target bounding box (center, size) \\

$d_t$, $d_{\mathrm{th}}$ & target distance and threshold \\

$\mathbf{p}_{\mathrm{cam}}$ & desired $(x,y)$ pixel coordinates \\

$\epsilon_{\mathrm{px}}$ & pixel alignment thresholds \\

$\sigma$ & outlier filter standard deviation \\

$M_t$ & CLIPSeg segmentation mask \\

$\epsilon_{\mathrm{mask}}$, $\epsilon_{\mathrm{area}}$ & pixel confidence threshold \\

$\mathbf{v}^{\mathrm{cmd}}_t$, $\psi^{\mathrm{cmd}}_t$ & commanded velocity and yaw \\

$T_t$, $\mathbf{R}_t$ & commanded thrust and attitude \\
\hline
\end{tabularx}
\vspace{-15pt}
\label{tab:notation}
\end{table}

\begin{algorithm}[t]
    \caption{CLIPSeg Tracking Inference}
    \label{alg:clipseg}
    \begin{algorithmic}[1]
      \Require frame $I$, context $c$, last-known bbox $b_{t-1}$
      \State $\hat{I} \gets$ crop-and-zoom $I$ around $b_{t-1}$ if available, else $I$
      \State $M \gets \sigma(\text{CLIPSeg}(\hat{I}, c))$
      \State $B \gets \{(x,y) : M(x,y) \geq \epsilon_{\text{mask}}\}$
      \State $B \gets \textsc{MorphOpenClose}(B)$
      \If{$|B| < \epsilon_{\text{area}}$}
          \State \Return \textsc{NotFound}
      \EndIf
    \State $B \gets \mathrm{RejectOutliers}(B, 3\sigma)$
\State $(c_x,c_y) \gets \mathrm{Mean}(B)$; $(w,h) \gets \mathrm{Extent}(B)$
\State \Return $(c_x,c_y,w,h)$
\end{algorithmic}
\end{algorithm}

Our method provides a modular interface for open-vocabulary vision, allowing different models and inference strategies to be selected based on the requirements of each behavior. We can configure the models to operate directly on the full image or use a crop-zoom strategy to restrict the search region. This flexibility is important because open-vocabulary models exhibit a trade-off between detection accuracy and inference latency, while closed-loop payload localization requires both reliable detections and sufficiently high update rates.

For frontal and downward navigation, we use a two-stage configuration, denoted by $\DetectVLM$, as shown in Fig.~\ref{fig:vlm_loop}. When initialization is required, an open-vocabulary detector, Grounding DINO~\cite{groundingDino}, first detects the target from the full image using the frontal context \(c_f\). Because this high-accuracy initialization can take up to \(1\,\mathrm{s}\), subsequent frames use the lighter CLIPSeg~\cite{CLIPSeg} model. Each frame is cropped around the previous detection, reducing the visual search space and enabling \(10\,\mathrm{Hz}\) tracking. The segmentation output is converted to a bounding box using Algorithm~\ref{alg:clipseg}, with notation summarized in Table~\ref{tab:notation}. In the algorithm, \textsc{RejectOutliers} removes samples outside a specified range, and \textsc{MorphOpenClose} performs denoising. A low-pass filter is then applied to the bounding-box coordinates to reduce oscillations from detection noise. For the transition to downward navigation, we modify the initialization step as described next.


The downward camera handoff uses a different initialization of the same framework. During the approach, the payload leaves the frontal camera view before entering the downward camera view. Rather than repeating the slower Grounding DINO initialization, we run CLIPSeg on the full downward image using context \(c_d\). Once the target is detected, the crop-zoom tracking loop resumes. 

\subsection{Navigation Behaviors and Vision Controllers}  
\label{subsec:navigation_behaviors}

\begin{algorithm}[t]
\caption{Frontal Visual Navigation}
\label{alg:front_visual_navigation}
\begin{algorithmic}[1]
\Require Frontal context $c_f$, distance threshold $d_{\mathrm{th}}$
\Ensure \textsc{Success} or \textsc{Failure}

\While{true}
    \State $\mathbf{b}_t \gets \DetectVLM(I_{f,t},c_f)$
    \If{$\mathbf{b}_t = \varnothing$}
        \State \Return \textsc{Failure}
    \EndIf

    \State $d_t \gets \mathrm{GetTargetDist}(\mathbf{b}_t,D_{f,t})$

    \If{$d_t < d_{\mathrm{th}}$}
        \State \Return \textsc{Success}
    \EndIf
    
    \State $(\mathbf{v}^{\mathrm{cmd}}_t,\psi^{\mathrm{cmd}}_t)
        \gets \mathrm{GetFrontalVel}(\mathbf{b}_t)$
    \State $(T_t,\mathbf{R}_t)
        \gets \mathrm{VelController}
        (\mathbf{v}^{\mathrm{cmd}}_t,\psi^{\mathrm{cmd}}_t)$
    \State $\mathrm{SendCommand}(T_t,\mathbf{R}_t)$
\EndWhile
\end{algorithmic}
\end{algorithm}

\begin{algorithm}[t]
\caption{Downward Visual Navigation}
\label{alg:downward_visual_navigation}
\begin{algorithmic}[1]
\Require Downward context $c_d$, descent height $h$, increment $\Delta h$, pixel threshold $\epsilon_{\mathrm{px}}$
\Ensure \textsc{Success} or \textsc{Failure}

\State $h_{\mathrm{desc}} \gets 0$

\While{$h_{\mathrm{desc}} < h$}
    \State $\mathbf{b}_t \gets \DetectVLM(I_{d,t},c_d)$

    \If{$\mathbf{b}_t = \varnothing$}
        \State \Return \textsc{Failure}
    \EndIf


    \If{$\|\mathbf{b}_{t,0:2}-\mathbf{p}_{\mathrm{cam}}\|_2 \leq \epsilon_{\mathrm{px}}$}
        \State $\mathrm{Descend}(\Delta h)$; $h_{\mathrm{desc}} \gets h_{\mathrm{desc}}+\Delta h$
    \Else
        \State $\mathbf{v}^{\mathrm{cmd}}_{xy,t}
            \gets \mathrm{GetDownwardVel}(\mathbf{b}_t, \mathbf{p}_{\mathrm{cam}})$
        \State $(T_t,\mathbf{R}_t)
            \gets \mathrm{VelController}(\mathbf{v}^{\mathrm{cmd}}_{xy,t})$
        \State $\mathrm{SendCommand}(T_t,\mathbf{R}_t)$
    \EndIf
\EndWhile

\State \Return \textsc{Success}
\end{algorithmic}
\end{algorithm}

\mrunal{
The BT executes navigation behaviors that run a VLM-based visual servoing loop using \(\DetectVLM\). In frontal navigation, \(\mathrm{GetTargetDist}(\mathbf{b}_t,D_{f,t})\) estimates the target distance \(d_t\) by averaging the depth values within the detected region after removing outliers. \(\mathrm{GetFrontalVel}\) then applies a proportional controller to drive the bounding-box center toward the camera center, producing velocity and yaw commands.

For downward navigation, \(\mathrm{GetDownwardVel}\) similarly applies a proportional controller to align the bounding-box center with the desired pixel location \(\mathbf{p}_{\mathrm{cam}}\), which is calibrated relative to the camera center and magnet position. Once the alignment error is below \(\epsilon_{\mathrm{px}}\), the vehicle descends by \(\Delta h\). In both behaviors, \(\mathrm{VelController}\) converts the commanded velocity and yaw into thrust \(T_t\) and attitude \(\mathbf{R}_t\), and \(\mathrm{SendCommand}\) forwards these commands to the low-level controllers. The two behaviors are summarized in Algorithms~\ref{alg:front_visual_navigation} and~\ref{alg:downward_visual_navigation}.
}

\subsection{Shared Autonomy}
\label{subsec:shared-autonomy}
Two complementary mechanisms build on the BT's reactive structure to support shared autonomy. First, mission-critical transitions can pause execution and explicitly request operator input before proceeding. These requests are embedded directly into the mission sequence and wrapped around a fallback node. This allows the tree to wait for operator approval before continuing to the safety branch. Second, independent of the current mission state, interrupt-level controls are evaluated at every tick, allowing the operator to pause and resume execution, redirect the mission to a designated recovery behavior, or cancel the active action. A cancelled action reports failure to its parent, allowing the existing fallback-and-contingency structure to handle operator intervention in the same way as an ordinary execution failure. Reusing this failure-and-recovery structure keeps the shared-autonomy logic modular and easy to extend. For example, if the operator pauses during payload transport, the \texttt{ResumableSequence} resumes from that step rather than repeating the preceding pickup sequence. A high-level overview of the shared-autonomy process is shown in Fig.~\ref{fig:cover_page}. 

\section{Experimental Results}~\label{sec:experimental_results}
\begin{figure*}[!t]
    \centering
    \includegraphics[
        width=\textwidth,
        trim={30 70 10 0}, 
        clip
    ]{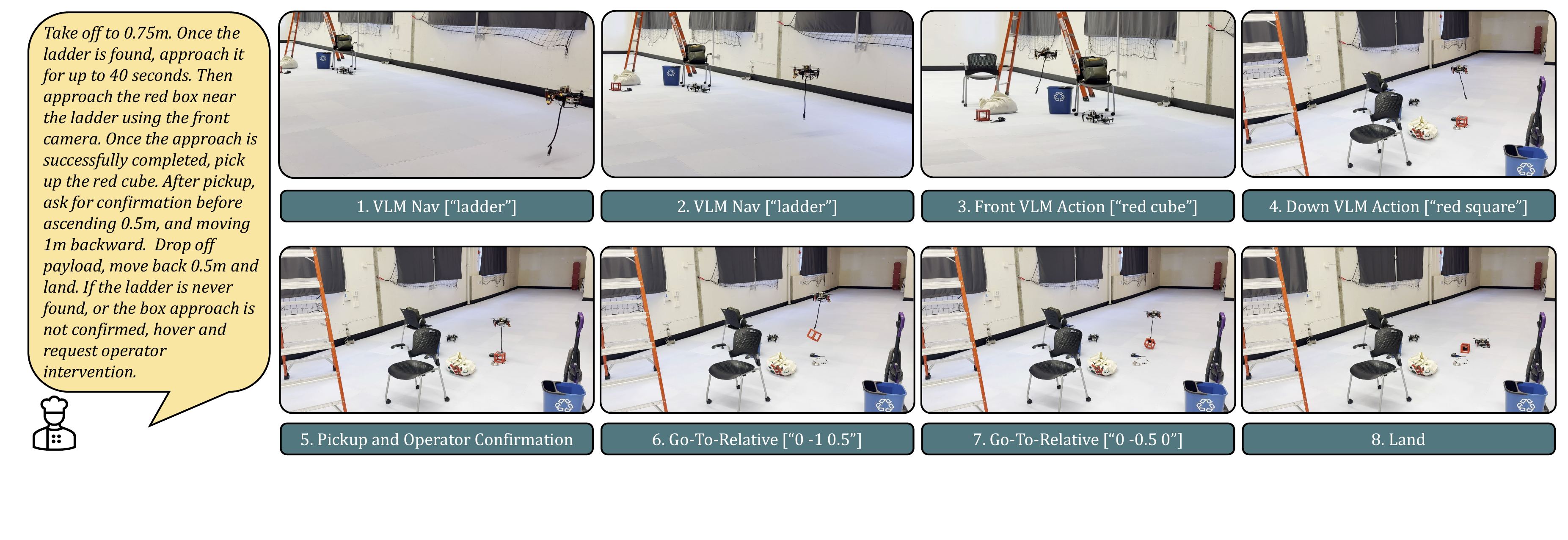}
    \caption{\textbf{A long-range payload transportation mission demonstrating the zero-shot deployment of Prompt2Fly.} The operator prompt, shown on the left, instructs the robot to locate the red box next to the ladder and transport it to the specified destination. Sequential snapshots of the experiment are shown on the right.}
    \label{fig:ladder_exp}
        \vspace{-10pt}
\end{figure*}

\miguel{We conducted various experiments to evaluate Prompt2Fly's ability to translate operator intent into safe, executable aerial transportation missions. We seek to answer the following:

\begin{itemize}
    \item[\textbf{Q1}] Can we one-shot generate BTs from NL using LLMs? How does generation reliability vary across language
        models of different capability tiers?
    \item[\textbf{Q2}] Can our method zero-shot generalize to previously unseen payloads and autonomously transport them?
    \item[\textbf{Q3}] Can the full system operate reliably in the real world with an operator in the loop?
\end{itemize}
}

Real-world experiments use the quadrotor shown in Fig.~\ref{fig:robot_rep}, which runs the PX4 autopilot with an NVIDIA Jetson Orin NX for onboard computation. LLM-based BT generation is performed through cloud-hosted models. The pickup mechanism consists of an electro-permanent magnet suspended from a cable. An Intel RealSense D455 provides forward-facing RGB and depth observations, while an Arducam IMX219 provides downward-facing images. A motion-capture system estimates the robot's linear and angular velocities. 

The accompanying supplementary material includes videos of the real-world experiments presented in this section, providing additional qualitative evidence of Prompt2Fly’s performance across the evaluated tasks.

\begingroup                              
\makeatletter                            
\renewcommand{\thesubsection}{Q\arabic{subsection}}        
\renewcommand{\thesubsectiondis}{\textbf{Q\arabic{subsection}}}
\renewcommand{\p@subsection}{\thesection-}          
\makeatother
\setcounter{subsection}{0}               

\subsection{Behavior Tree Generation And LLM Benchmarking}
\miguel{
We evaluate the ability of different LLMs to generate BTs across a diverse suite of mission prompts. We assess each generated tree against four criteria: whether it is (Tier 1) syntactically valid, (Tier 2) executable by the behavior-tree engine, (Tier 3) behaviorally correct under an automated pass-criteria check, and (Tier 4) semantically validated by a human expert. We report Tier 4 as Success in Table~\ref{tab:bt-benchmark}. This lets us quantify both how often generation succeeds and how many self-correction rounds are needed.

The suite spans 38 prompts covering 11 unique mission categories, including multi-waypoint navigation, circular orbit inspection, operator-in-the-loop confirmation, and payload transportation. Several prompts are designed to test reasoning beyond simple command translation. For example, one prompt asks the platform to orbit a point while avoiding an obstacle that intersects the requested circular path, requiring the generated BT to account for safety constraints while executing the orbit rather than simply following the nominal motion primitive. The complete benchmark suite will be made available on the project website.

}


\begin{table}[t]
\centering
\caption{38-prompt platform benchmark suite. 
Success reports the number of prompts validated as correct by a human expert. Tier 1-3 give the breakdown across the automated 
validation stages. Retry is the 
\% of prompts requiring at least one self-correction round.}
\label{tab:bt-benchmark}
\small
\setlength{\tabcolsep}{3.2pt}
\begin{tabular}{lccccc}
\toprule
Model & Success & Tier 1 & Tier 2 & Tier 3 & Retry \\
\midrule
Claude Opus 5             & 38 & 38 & 38 & 34 & 3\%  \\
Gemini 3.5 Flash          & 38 & 38 & 38 & 33 & 8\%  \\
GPT-5.2                   & 37 & 38 & 38 & 34 & 8\%  \\
Claude Sonnet 5           & 37 & 38 & 38 & 35 & 24\% \\
GPT-4o                    & 36 & 38 & 38 & 34 & 3\%  \\
Gemini 3.1 Pro            & 36 & 38 & 38 & 38 & 11\% \\
GPT-4o mini               & 34 & 38 & 38 & 28 & 34\% \\
Qwen2.5-Coder 7B          & 22 & 37 & 32 & 22 & 61\% \\
Llama 3.1 8B              & 10 & 29 & 26 & 10 & 61\% \\
\bottomrule
\end{tabular}
    \vspace{-15pt}
\end{table}

\miguel{
The self-correction loop is highly effective at repairing structural errors. All hosted models converge to valid XML within three attempts (Tier 1) on every prompt after retries, while the local models show more limited recovery: Qwen2.5-Coder reaches structural validity on 37 of 38 prompts (97\%) despite a 61\% retry rate, and Llama~3.1 reaches only 29 of 38 (76\%) at the same 61\% retry rate. However, structural convergence does not guarantee semantic correctness because the correction loop only receives Tier~1 feedback. The orbit-obstacle prompt illustrates this gap: five of nine models produce trees that pass the automated checks yet still command an orbit whose path intersects the obstacle. Only Claude Opus~5 explicitly reasons about the orbit geometry and adds a vertical offset so the full circular trajectory remains clear. This motivates Tier~4 human-expert review and the layered evaluation design, which together assess syntactic validity, executability, behavioral correctness, and prompt-level semantic correctness.

Overall, the frontier models evaluated in our benchmark achieve higher generation reliability than the smaller open-weight models. Across the six frontier models, $76-97\%$ of prompts produce a structurally valid and executable tree on the first attempt, and all converge to $38/38$ after self-correction. In contrast, the smaller open-weight models show lower first-pass reliability and weaker recovery.
}

\subsection{Transporting Arbitrary Objects in the Real World}

\begin{table}[t]
\centering
\caption{Real-world payload transportation and shared-autonomy trials.}
\label{tab:payload_trials}

\setlength{\tabcolsep}{6pt}
\begin{tabularx}{\columnwidth}{
    @{}
    >{\raggedright\arraybackslash}p{0.6\columnwidth}
    c
    c
    @{}
}
\toprule
\textbf{Mission Type} & \textbf{Trials} & \textbf{Success} \\
\midrule

Full Transportation Missions & 16 & 10 \\

Downward Approach Only & 8 & 6 \\

Shared Autonomy & 4 & 4 \\

\midrule
\textbf{Total} & \textbf{28} & \textbf{20} \\

\bottomrule
\end{tabularx}
    \vspace{-15pt}
\end{table}






To evaluate whether Prompt2Fly generalizes across arbitrary payloads and mission scenarios, we conduct a series of real-world experiments spanning diverse environments, objects, and NL mission requests. These objects are shown in Fig.~\ref{fig:robot_rep}. In addition to complete transportation missions, we conduct downward-approach-only trials, as this phase requires precise alignment while compensating for payload swing. In these trials, the robot takes off near the target and directly triggers the downward visual sequence.
The results of these experiments are summarized in Table~\ref{tab:payload_trials}. The primary failure modes were magnet misalignment during pickup (5 trials) and unreliable object detection (3 trials).

We first demonstrate that Prompt2Fly can execute complex, multi-step BTs, as shown in Fig.~\ref{fig:gen_BT}. In one of the experiments, the operator instructs the quadrotor to locate the red cube next to the ladder and transport it to a specified destination. The snapshots in Fig.~\ref{fig:ladder_exp} show its execution, with the quadrotor navigating through the cluttered environment and approaching the ladder until the payload becomes visible. For each vision-conditioned behavior, the LLM generates behavior-specific visual context that is provided to the VLM during execution. In particular, frontal and downward navigation receive different context to account for changes in the payload's appearance across viewpoints. For the red cube, which does not contain a bullseye marker, the LLM describes the target as a ``red square'' for the downward-facing camera. The robot then transitions from frontal navigation to a downward visual approach for pickup alignment. After operator confirmation, it picks up the payload and transports it to the specified goal. This demonstrates successful object detection and pickup even in cluttered scenes without a predefined visual marker.

Additional experiments demonstrate that the payload does not need to be visible at takeoff or conform to simple geometric shapes. For the yellow cube in Fig.~\ref{fig:cover_page}(C), the generated BT includes a yaw-until-found behavior, during which the quadrotor rotates in place until it detects the target before beginning its approach. Figures~\ref{fig:cover_page}(B) and (D) further demonstrate generalization to visually and geometrically more complex objects, including a tomato sauce can and another quadrotor. These experiments show that the same language, perception and navigation pipeline can be used to detect, pick up, and transport arbitrary payloads without object-specific training.

This object-level generalization is enabled by the underlying open-vocabulary vision models. Consequently, the framework directly benefits from future advances in  higher-capacity models that improve segmentation, tracking, and object-localization performance.

\subsection{Shared-Autonomy Missions with an Operator in the Loop}
We demonstrate Prompt2Fly’s ability to incorporate operator feedback during safety-critical transitions through the reactive structure of BTs. 

We validate the interrupt-level and mission-critical-transition mechanisms described in Section~\ref{subsec:shared-autonomy} across four real-world shared-autonomy trials, summarized in Table~\ref{tab:payload_trials}. Mission-critical intervention points are embedded directly into the BT through \texttt{Confirm} behaviors, as shown in Fig.~\ref{fig:gen_BT}, where execution pauses until operator input is received. The trials include pausing and resuming mid-mission, redirecting to a recovery behavior, and cancelling an in-flight action. For example, the operator pauses the robot at an arbitrary point, inspects the BT to determine the next planned behavior, verifies that the robot and environment are safe, and then resumes execution. Similarly, after payload pickup, execution reaches the \texttt{Confirm Drop Off?} behavior, allowing the operator to visually verify that the payload is correctly attached before authorizing transportation. The accompanying supplementary material shows BT execution and progression across various shared-autonomy scenarios. In all trials, the operator was able to intervene and the system transitioned to the intended behavior.

These experiments highlight the benefits of BTs for shared autonomy. Their reactive and interpretable structure allows the operator to intervene between safety-critical transitions, modify execution in response to unexpected events, and safely redirect the mission without restarting the overall task.

\begin{figure}[!t]
    \centering
    \includegraphics[width=\columnwidth, trim=20 0 40 110, clip]{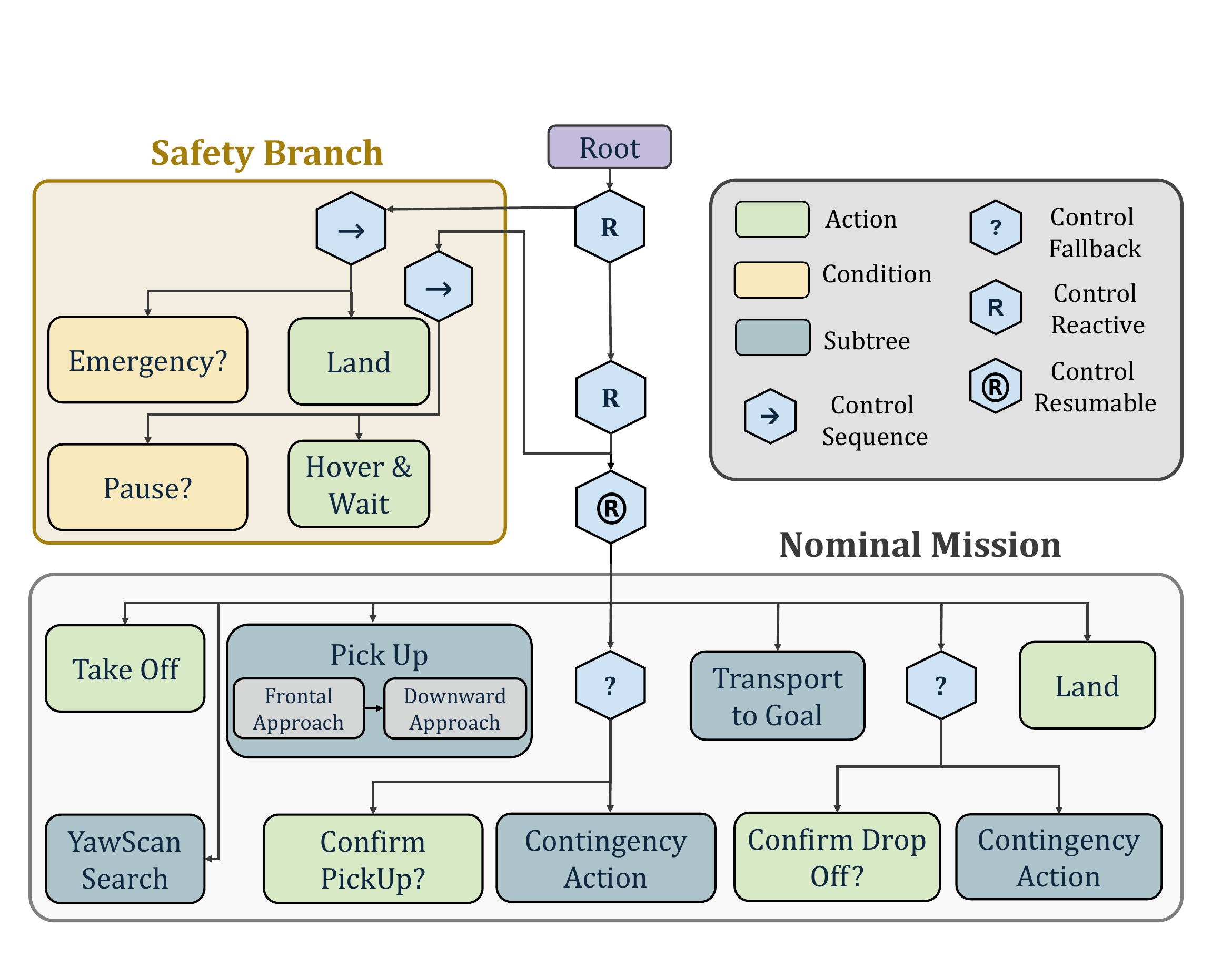}
    \caption{\textbf{LLM-generated BT for a payload transportation mission.} The nominal mission executes takeoff, visual payload pickup, transport, drop-off, and landing, with operator confirmation and contingency behaviors at mission-critical transitions. Reactive and resumable control nodes allow execution to transition between nominal, safety, and operator-intervention behaviors. The safety branch is triggered when any subtree in the nominal mission returns a failure.}
    \label{fig:gen_BT}
    \vspace{-15pt}
\end{figure}


\section{Conclusion}~\label{sec:conclusion}
\miguel{In this paper,  we presented Prompt2Fly, a hierarchical framework that translates NL requests for payload-transportation tasks  into executable BTs. An LLM, grounded in the available aerial transportation skills, generates a BT composed of verified behaviors, including vision-language perception behaviors that locate and track arbitrary, previously unseen payloads from egocentric observations. Safety-critical transitions, such as payload pickup confirmations and emergency stops, are exposed as explicit nodes within the tree, allowing an operator to supervise or halt execution while preserving the reactive BT structure. We validated this architecture through real-world flight experiments spanning diverse payloads and mission structures, including a multi-step transportation mission and four open-vocabulary pickup case studies. Collectively, these experiments show that the generated trees execute reliably on physical hardware without payload or mission-specific engineering.

Building on this architecture, we plan to integrate the VLM and visual-servoing modules into a single VLA, providing a more streamlined vision-to-control pipeline. Given the reliability of the current system, we are interested in using it to generate training data for payload transportation tasks. Since perception and navigation data are collected using methods that rely only on onboard sensing, the resulting policy remains grounded in observations available to the robot at deployment.
}

\bibliographystyle{IEEEtran}	
\bibliography{referencesGL}
\end{document}